\documentclass[letterpaper]{article} 
\usepackage[preprint]{aaai2027}  
\usepackage[hyphens]{url}  
\usepackage{graphicx} 
\usepackage{natbib}  
\usepackage{caption} 
\usepackage{algorithm}
\usepackage{algorithmic}

\usepackage{newfloat}
\usepackage{listings}
\DeclareCaptionStyle{ruled}{labelfont=normalfont,labelsep=colon,strut=off} 
\floatstyle{ruled}
\newfloat{listing}{tb}{lst}{}
\floatname{listing}{Listing}

\usepackage{booktabs}
\usepackage{amsmath}
\usepackage{amssymb}
\usepackage{colortbl}

\title{Learning What to Remember: Generative Memory Alignment via Downstream Verifiable Rewards}
\author{
    Mengyu Xiang\equalcontrib, Xingchen Liu\equalcontrib, Kehan Chen, Jian Xu\corresponding
}
\affiliations{
    Taobao \& Tmall Group of Alibaba, Beijing, China\\
    \{xiangmengyu.xmy,xingwei.lxc,kehan.ckh,xiyu.xj\}@taobao.com
}

\begin{document}

\maketitle

\begin{abstract}
As large language models increasingly tackle complex inference tasks in personalized services, generative memory has become central to modeling user preferences and behavioral patterns. However, maximizing the utility of generated memory content for downstream tasks remains a key challenge. Existing heuristic methods neglect downstream contributions, while methods that introduce downstream feedback suffer from coarse credit assignment, hindering attribution of gains to specific memory content and limiting cross-task transfer. To address these issues, we propose a generative memory alignment method that uses verifiable downstream rewards to learn what should be remembered through adaptive dimensional structures and fine-grained attribution. First, memory is organized into a structured representation, where dimensions are dynamically selected and expanded from a candidate pool to diversify sampling and enable dimension-wise evaluation and optimization. Second, a fine-grained reward attribution mechanism is introduced to derive training supervision for memory optimization from a verifiable downstream task reward, an auxiliary dimension setting reward, and content-level credit assignment signals. Across multi-domain public datasets and evaluation types, our method achieves state-of-the-art results on the majority of downstream scenarios and remains competitive on the rest. In an unseen large-scale industrial copywriting scenario, the method further improves online effectiveness by 3.3\%, demonstrating strong generalization and transferability.
\end{abstract}


\section{Introduction}

As Large Language Models (LLMs) take on increasingly complex reasoning and decision-making roles in personalized services, generative memory is emerging as a key vehicle for modeling user preferences, merchant states, and behavioral patterns \cite{tan2025prospect}. Unlike factual or numerical records that merely store observed attributes, metrics, and events, complex personalized tasks require memory to distill scattered facts into preferences, regularities, and attribution cues that directly support downstream objectives. How to produce such memory and decide what to remember is the focus of this work.

\begin{figure}[t!]
\centering
\includegraphics[width=0.9\columnwidth]{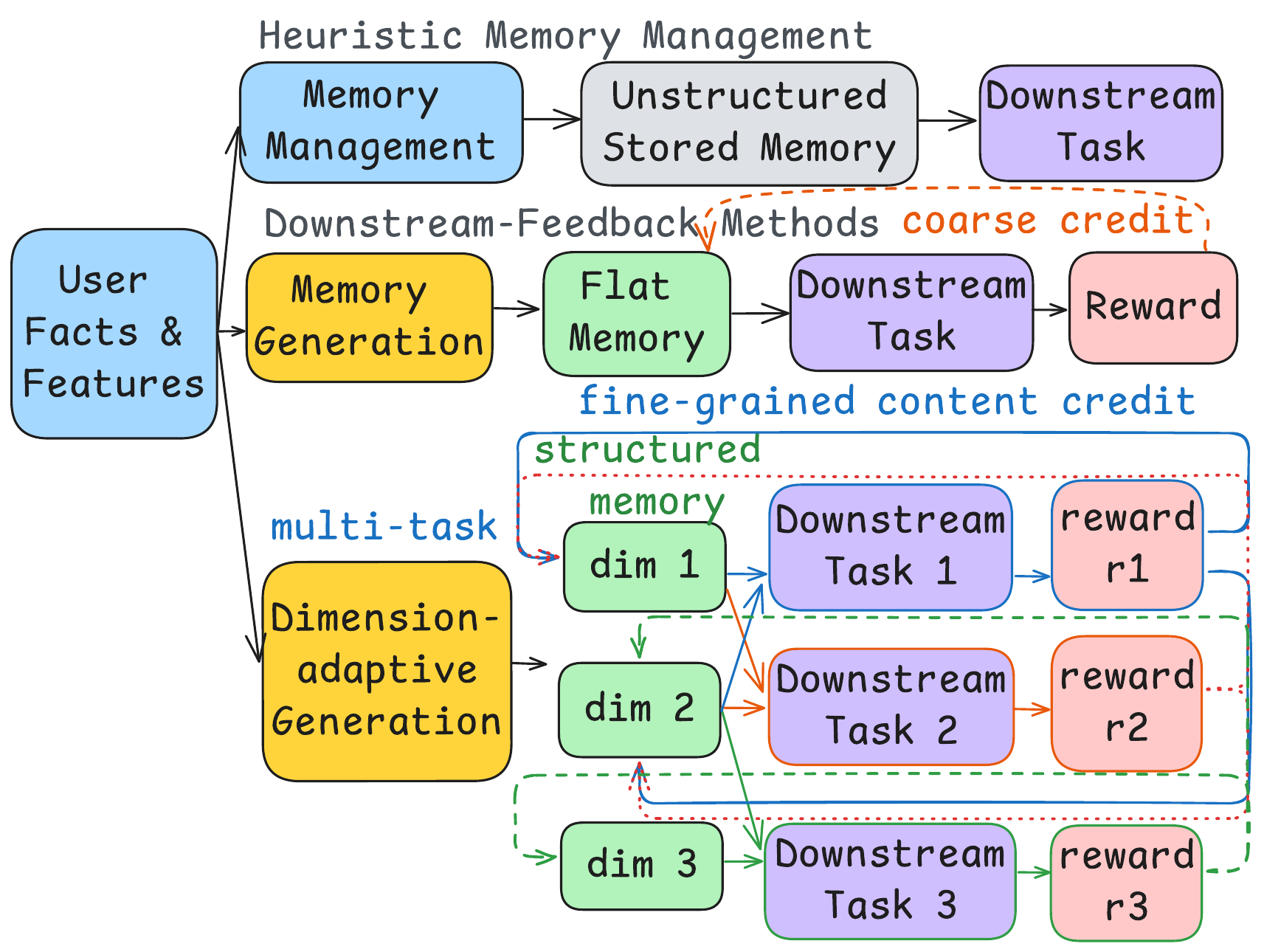}
\caption{Three paradigms for generative memory: prior methods focus on memory management or sample-level feedback, while ours introduces dimension-adaptive structure and content-level credit assignment from verifiable outcomes.}
\label{fig:merit-overview}
\end{figure}

As illustrated in Figure~\ref{fig:merit-overview}, prior memory methods have focused on memory management, improving reuse through storage, retrieval, and updating mechanisms. By addressing how to remember, they help models recall historical information during long-term interactions. However, these mechanisms are designed for memory maintenance and access. They rarely decide which content should be retained and offer limited support for aligning memory content with downstream task utility.

Recent studies optimize memory generation for downstream tasks such as recommendation, generation, and decision-making by using task performance, self-supervised objectives, or personalized rewards as training signals. However, their supervision is typically aggregated at the sample or output level, resulting in coarse credit assignment that obscures how individual memory components contribute to task outcomes.

This gap gives rise to two core challenges for learning what to remember. \textit{First}, existing methods typically generate memory as a single unstructured text block and optimize it only as a whole, which prevents independent adjustment of different content components and restricts exploration over memory structure and expression. \textit{Second}, downstream rewards are rarely converted into verifiable, fine-grained attribution signals that reveal how memory structure, specific content, and memory usage each contribute to performance gains. Such attribution can guide decisions about what to remember and support generalization across tasks.

To address these issues, we propose a generative memory alignment method based on verifiable downstream rewards, i.e., reward signals computed directly from measurable downstream task outcomes rather than learned preference proxies. The method learns what should be remembered through a dimension-adaptive memory structure and fine-grained credit assignment. It organizes memory into a dimension-adaptive structured representation and dynamically selects and expands dimensions from a candidate dimension pool, increasing sampling diversity during training and enabling dimension-wise evaluation and optimization. Two complementary reward signals and a content-level credit assignment mechanism convert downstream task utility into fine-grained supervision that assigns gains to specific memory content and dimensional configurations.

The contributions of this paper are summarized as follows:
\begin{itemize}
    \item We introduce a dimension-adaptive generative memory representation that dynamically selects and expands semantic dimensions from a candidate pool, improving sampling diversity and enabling component-wise evaluation and optimization.
    \item We propose a fine-grained reward attribution framework that integrates a verifiable downstream task reward, an auxiliary dimension setting reward, and content-level credit assignment into fine-grained training supervision.
    \item The memory produced by our method transfers beyond the tasks it is trained on, achieving state-of-the-art performance on most in-training downstream scenarios and a 3.3\% online lift in an unseen industrial advertiser acquisition copywriting scenario.
\end{itemize}

\begin{figure*}[t!]
\centering
\includegraphics[width=\textwidth]{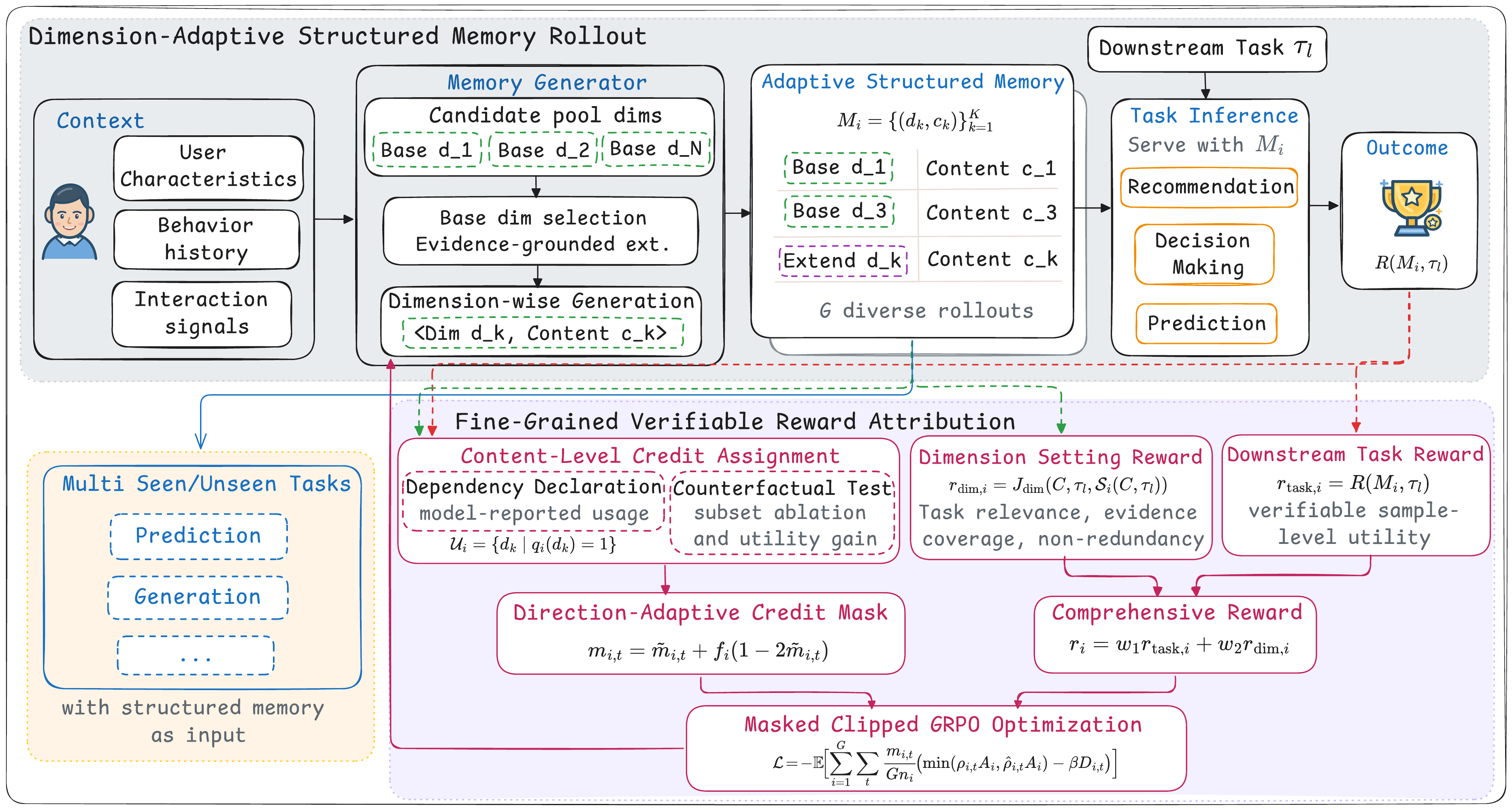}
\caption{Overview of the proposed method, comprising two components. The first is Dimension-Adaptive Structured Memory, where a memory generator produces task-conditioned memory over semantic dimensions selected from a candidate pool and adaptively expanded with input evidence. The second is Fine-Grained Verifiable Reward Attribution, which derives training supervision from a verifiable task reward, an auxiliary dimension setting reward, and content-level credit assignment signals.}
\label{fig:method-overview}
\end{figure*}

\section{Related Work}

\subsection{Memory Management Methods}

Memory management methods primarily focus on memory construction, retrieval, and organization to enable long-term information reuse. For memory construction and retrieval, Generative Agents \cite{park2023generative} organizes observations into importance-weighted memory streams with reflection. MemoryBank \cite{zhong2024memorybank} maintains user memory banks with update and forgetting mechanisms for personalized dialogues. Hello Again \cite{li2025helloagain} embeds cross-session memories into personalized agents for interaction continuity. LongMemEval \cite{wang2025longmemeval} further provides evaluation tasks to assess memory localization and utilization across multi-session histories.

Other works improve retrieval efficiency and organizational structure. MemGuide \cite{memguide2026} addresses task-aware memory selection to reduce irrelevant history interference. LightMem \cite{lightmem2026} employs small models for lightweight retrieval and consolidation. A-MEM \cite{amem2025} builds associative memory structures through LLM-generated links that evolve with interactions. On structured memory representations, MemInsight \cite{salama2025meminsight} autonomously extracts key-value attributes. PAMU \cite{sun2026pamu} maintains preference memories over predefined dimensions using sliding-window statistics.

These methods advance memory management yet primarily target retrieval, updating, and efficiency. Even when structured representations are adopted, the dimensions are typically fixed or heuristically defined rather than learned from task feedback, and none offers a mechanism to attribute downstream performance gains to specific memory content.

\subsection{Downstream-Feedback Memory Optimization}

A second line of work optimizes memory or profile generation using downstream feedback, including task performance, self-supervised objectives, and task-specific rewards. For agent experience accumulation, Reflexion \cite{shinn2023reflexion} forms reflective memories through language feedback. ExpeL \cite{zhao2024expel} extracts reusable rules from historical tasks. Agent Workflow Memory \cite{awm2025} learns reusable task workflows. Fine-Mem \cite{finemem2026} applies fine-grained feedback to improve long-range memory writing, retrieval, and updating. For personalized memory optimization, LettinGo \cite{lettinGo2025} generates interpretable user profiles for recommendation. BUMP \cite{bump2026} learns user profiles through self-supervised objectives. BLUE \cite{blue2026} aligns text profiles with user embeddings via recommendation objectives. TagPR \cite{jin2025tagpr} combines supervised fine-tuning with multi-stage reinforcement learning for personalized reasoning. Value-Driven MAG \cite{valuemag2026} constrains memory selection and generation by task value. P-GenRM \cite{pgenrm2026} provides user-specific generative preference supervision signals.

Although these methods couple memory with downstream objectives, their supervision signals largely remain at the sample or output level. This makes it difficult to attribute performance gains to specific memory content or structural configurations. Some methods align the reasoning process without addressing what content should be stored. Others leverage output-level rewards but cannot localize the memory fragments driving the gains. In contrast, we directly align generative memory with verifiable downstream rewards over a dimension-adaptive structure, and convert downstream utility into fine-grained content-level credit assignment.

\section{Method}

\subsection{Problem Formulation}

Personalized memory generation aims to extract memory content from user context that supports inference across multiple downstream tasks. Given a personalized context $C$ and a downstream task set $\mathcal{T}=\{\tau_1,\tau_2,\dots,\tau_L\}$, a generative model $G_\theta$ produces a task-conditioned candidate memory $M_i=G_\theta(C,\tau_l)$ for each instance associated with a task $\tau_l\in\mathcal{T}$, and the memory is evaluated through observable task utility $R(M_i,\tau_l)$. The resulting task utilities serve as verifiable feedback to learn a memory generator that adapts its content to each task instance. We propose a generative memory alignment method via downstream verifiable rewards, which learns \textit{what to remember} through dimension-adaptive structured memory and fine-grained attribution.

\subsection{Overview}

As shown in Figure~\ref{fig:method-overview}, the proposed method consists of two parts. The first part proposes dimension-adaptive structured memory, where a memory generator produces task-conditioned structured memories through selectable and expandable semantic dimensions. The second part proposes fine-grained verifiable reward attribution, transforming task utility, dimension setting rationality, and content-level credit into training signals. The former provides attributable structural units, while the latter optimizes dimension selection, dimension extension, and credited dimension content.

\subsection{Dimension-Adaptive Structured Memory}

To address the challenge of independently evaluating and optimizing overall text memory, this paper proposes dimension-adaptive structured memory, using semantic dimensions as the basic unit for memory generation. This design defines the structure space using a domain-generic candidate dimension pool and allows the model to supplement a small number of extended dimensions based on input evidence, thus balancing structural controllability and diverse representation.

Specifically, the system pre-constructs a candidate dimension pool $\mathcal{D}=\{d_1,d_2,\dots,d_N\}$ by an LLM summarizing domain-generic priors from training data. Each dimension corresponds to a memory perspective with stable meaning in the current domain, such as user preferences, behavioral patterns, interaction intentions, scene constraints, and task evidence. Given a personalized context $C$ and a downstream task $\tau_l$, the model selects a set of basic dimensions from $\mathcal{D}$ and generates a small number of adaptive extended dimensions supported by input evidence, together forming the dimension set $\mathcal{S}_i(C,\tau_l)$ of the $i$-th candidate memory, whose size is bounded by a preset maximum $K\le K_{\max}$. The final memory is represented as a set of dimension-content pairs, one for each dimension in $\mathcal{S}_i(C,\tau_l)$:
\begin{equation}
\label{eq:memory-representation}
M_i=\{(d_k,c_k)\}_{k=1}^{K},
\end{equation}
where $d_k$ represents the base dimension or adaptive extended dimension, and $c_k$ represents the corresponding content generated by the generative model conditioned on $C$, $\tau_l$, and $d_k$, ensuring that each piece of content is confined to a single dimension. The candidate dimension pool provides domain priors to constrain the structure space, while the extended dimensions are only used to supplement individualized information not covered by the candidate pool.

This structure brings two direct benefits. \textit{First}, each dimension corresponds to an independent content unit that can be evaluated, attributed, and optimized individually. \textit{Second}, variable dimension setting improves the diversity of rollout sampling in Group Relative Policy Optimization (GRPO) \cite{shao2024deepseekmath} training, allowing the model to explore different combinations of base and extended dimensions across samples, thereby increasing the scope of what to remember.

\subsection{Fine-Grained Verifiable Reward Attribution}

To address the difficulty of pinpointing specific memory contributions in downstream task rewards, we propose fine-grained verifiable reward attribution, which progressively narrows overall feedback to the dimension-level content used by downstream inference. This mechanism comprises three complementary signals: a verifiable downstream task reward from observable outcomes, an auxiliary dimension setting reward evaluating selected dimensions, and a content-level credit assignment signal. The first two constitute sample-level training rewards. The third forms a progressive attribution chain from task results to dimension structure to content, without producing an independent reward score.

\textbf{Downstream Task Reward.} The downstream task reward measures the overall contribution of a task-conditioned structured memory to the final task performance. Given a generated memory $M_i$ and a downstream task $\tau_l$, we compute the downstream task reward through the task utility function:
\begin{equation}
\label{eq:task-reward}
r_{\text{task},i}=R(M_i,\tau_l).
\end{equation}

This verifiable reward guides memory generation by providing feedback based on observable downstream task outcomes. It measures sample-level utility but cannot identify contributing dimensions or content, motivating separate signals for dimension setting and content attribution.

\textbf{Dimension Setting Reward.} The dimension setting reward is used to evaluate whether the dimensions selected and expanded by the model are suitable for the current input and downstream tasks. An LLM evaluator is introduced to assess the dimension set \cite{zheng2023judging}, addressing the risk that candidate dimension selection may be too narrow or that expanded dimensions may deviate from the task. Given the context $C$, the task $\tau_l$, and the dimension set $\mathcal{S}_i(C,\tau_l)$ of the $i$-th candidate memory, the evaluator scores the dimension set based on task relevance, evidence coverage, and dimension non-redundancy:
\begin{equation}
\label{eq:dimension-reward}
r_{\text{dim},i}=J_{\text{dim}}(C,\tau_l,\mathcal{S}_i(C,\tau_l)),
\end{equation}
where $J_{\text{dim}}$ represents the dimension setting evaluation function. This reward does not evaluate the dimension content itself, but evaluates whether the model has chosen an appropriate analytical perspective. Through this signal, the model can learn which dimensions different data should generate memories from, and generate extended dimensions that match the input features when necessary. This signal comes from LLM evaluation rather than observable task outcomes, serving as an auxiliary rather than verifiable reward.

\textbf{Content-Level Credit Assignment.} To identify the memory content underlying downstream task feedback, we propose a content-level credit assignment mechanism that uses a binary indicator $q_i(d_k)\in\{0,1\}$ to mark dimension $d_k$ for credit assignment. The choice of approach depends on the downstream model. Dependency-declaration credit assignment requires the downstream model to report the memory dimensions it depends on when producing the task result. We set $q_i(d_k)=1$ for each reported dimension present in the candidate memory. Dimension-counterfactual credit assignment uses leave-one-out: for dimension $d_k$, we construct $M_i\setminus d_k$ by removing its associated content from $M_i$ and compute the marginal utility loss:
\begin{equation}
\label{eq:single-dimension-credit}
\Delta_i(d_k)=R(M_i,\tau_l)-R(M_i\setminus d_k,\tau_l).
\end{equation}
When $\Delta_i(d_k)>0$, or when removing $d_k$ leaves the memory empty, we set $q_i(d_k)=1$. To reduce evaluation cost for memories with many dimensions, we can approximate leave-one-out by removing subsets $S_p\subseteq\mathcal{S}_i(C,\tau_l)$:
\begin{equation}
\label{eq:group-dimension-credit}
\Delta_i(S_p)=R(M_i,\tau_l)-R(M_i\setminus S_p,\tau_l).
\end{equation}
When $\Delta_i(S_p)>0$, dimensions in $S_p$ receive group-level credit. Either approach yields the effective dimension set $\mathcal{U}_i=\{d_k\mid q_i(d_k)=1\}$, with declaration using reported dependencies and counterfactual using the removal criteria above. Credit assignment yields no independent reward score. Instead, it attributes downstream feedback to specific dimension-content pairs via a base attribution mask:
\begin{equation}
\label{eq:base-mask}
\tilde{m}_{i,t}=\mathbf{1}[t\in I_i^{\mathrm{sel}}\cup{\textstyle\bigcup\nolimits_{d_k\in\mathcal{U}_i}} I_i(d_k)],
\end{equation}
where $I_i^{\mathrm{sel}}$ contains the indices of tokens overlapping selection declarations or dimension keys in $M_i$, and $I_i(d_k)$ contains the indices of tokens overlapping the content of $d_k$. The direction rule is channel-dependent. Let $f_i=1$ when counterfactual credit is used and $A_i<0$, with $A_i$ the group-normalized advantage defined in the optimization objective below, and $f_i=0$ otherwise, so declaration keeps the base mask for both advantage signs while counterfactual inverts it on below-mean samples to protect contributing content. The direction-adaptive credit mask is
\begin{equation}
\label{eq:credit-mask}
m_{i,t}=\tilde{m}_{i,t}+f_i\bigl(1-2\tilde{m}_{i,t}\bigr).
\end{equation}
Declaration credit reinforces mask-selected tokens on above-mean samples and penalizes them on below-mean samples. Counterfactual credit reinforces contributing tokens on above-mean samples and excludes selection and contributing tokens from below-mean losses, penalizing non-contributing tokens on below-mean samples.

\subsection{Optimization Objective}

We sample structured memories $\{M_i\}_{i=1}^{G}$ for the same context. Each sample's comprehensive reward combines its downstream task and dimension setting rewards:
\begin{equation}
\label{eq:combined-reward}
r_i=w_1r_{\text{task},i}+w_2r_{\text{dim},i}.
\end{equation}
The reward $r_i$ is then normalized within the candidate memory set to obtain an advantage estimate $A_i$. The generative model is updated with clipping and KL regularization under the direction-adaptive credit mask:
\begin{equation}
\label{eq:grpo-objective}
\mathcal{L}\!=\!-\mathbb{E}\!\Bigl[\sum_{i\in I_+}\sum_t\frac{m_{i,t}}{Gn_i}\!\bigl(\min(\rho_{i,t}A_i,\hat{\rho}_{i,t}A_i)-\beta D_{i,t}\bigr)\Bigr],
\end{equation}
where $n_i=\sum_t m_{i,t}$ counts active tokens and $I_+$ indexes candidates with $n_i>0$. The current-to-old policy ratio $\rho_{i,t}$ has clipped value $\hat{\rho}_{i,t}=\text{clip}(\rho_{i,t},1-\epsilon,1+\epsilon)$. $D_{i,t}$ is the KL divergence to the reference policy $\pi_{\text{ref}}$, with coefficient $\beta$. Normalization by $n_i$ prevents long sequences from dominating optimization.

\section{Experiments}

\subsection{Experimental Setup}

\paragraph{Datasets.} We evaluated the proposed method on three benchmarks spanning recommendation, budget prediction, and dialogue memory: Amazon Reviews 2023 \cite{hou2024bridging}, Budget, and PersonaMem \cite{jiang2025personamem}. Amazon Reviews covers the Books, Clothing, and Electronics domains. We use these three domains to assess whether generated user memory improves item ranking. PersonaMem evaluates dialogue memory on PersonaMem-v1, while the memory generator is trained on the official training split of PersonaMem-v2~\cite{jiang2025personamemv2}. Budget is a dataset we constructed for merchant budget change prediction, generating memory from numerical merchant features for forecasting, with 500 samples for training and validation and 1,000 test samples averaging 362 fields and 6,362 characters.

To further examine generalization, we transferred the model trained solely on PersonaMem to HaluMem \cite{chen2025halumem} and LoCoMo \cite{maharana2024locomo} without any target-benchmark fine-tuning. HaluMem evaluates hallucination robustness in extraction and QA, and LoCoMo evaluates open-domain long-conversation QA.

\paragraph{Baselines.}
We compared two categories of baselines: memory content optimization and memory management. Memory content optimization baselines address what to remember most directly. BLUE \cite{blue2026} optimizes user profiles via representation alignment, BUMP \cite{bump2026} optimizes dynamic profiles with downstream feedback, and LettinGo \cite{lettinGo2025} optimizes user profiles for recommendation with a DPO preference learning objective.

Memory management baselines maintain user information by extracting, retrieving, updating, and selecting memories. A-MEM \cite{amem2025} organizes user memories for retrieval, Mem0 \cite{chhikara2025mem0} maintains user memory with task-conditioned retrieval, LightMem \cite{lightmem2026} reduces long-history processing cost through lightweight memory selection, and DeltaMem \cite{zhang2026deltamem} is training-free, whereas DeltaMem-RL fine-tunes the memory manager with GRPO.

\paragraph{Implementation Details.}
The proposed method was implemented using Qwen3-4B \cite{qwen3techreport} and Qwen3.6-35B-A3B \cite{qwen36_35b_a3b}, and trained with the ROLL framework on 16 GPUs. Both rewards are normalized to [0,1] before weighting, with the judge score rescaled by score/10. The task reward is NDCG@10 on Amazon and binary correctness on Budget and dialogue tasks. In GRPO training, 8 rollout samples were used per prompt. For memory generation, the maximum number of dimensions was 9, including up to 2 extended dimensions. Credit assignment used dependency-declaration for LLM downstream models and dimension-counterfactual otherwise. On Amazon Reviews, we used Clothing as the training domain and evaluated the trained model on all three domains. For long dialogues, we selected relevant turns or split the history into chunks before generating memories. In generalization experiments, the dimension pool was constructed solely from training data without access to target-domain samples. For evaluation, we report recommendation ranking metrics on Amazon Reviews, six-class accuracy and weighted F1 on Budget, and overall accuracy and scores for seven subtasks on PersonaMem. For the transfer benchmarks, we report memory extraction scores and question answering accuracy on HaluMem, and BLEU-1, F1, and LLM-as-Judge \cite{zheng2023judging} scores on LoCoMo \cite{maharana2024locomo}.

\subsection{Main Results}

\begin{table*}[ht]
\centering
\footnotesize
\renewcommand{\arraystretch}{1.10}
\setlength{\tabcolsep}{4.5pt}
\begin{tabular*}{\textwidth}{l@{\extracolsep{\fill}}rrrrrrrr}
\toprule
& \multicolumn{2}{c}{Budget} & \multicolumn{6}{c}{Amazon Reviews} \\
\cmidrule(lr){2-3}\cmidrule(lr){4-9}
Method & Accuracy & F1 & C-N@10 & C-R@10 & B-N@10 & B-R@10 & E-N@10 & E-R@10 \\
\midrule
BLUE & 18.30 & 17.43 & 0.143 & 0.266 & \textbf{0.291} & 0.466 & 0.130 & 0.250 \\
BUMP & 18.60 & \underline{17.64} & 0.140 & 0.264 & \underline{0.274} & \underline{0.469} & \underline{0.135} & \underline{0.263} \\
LettinGo & \underline{19.30} & 16.20 & \underline{0.146} & \underline{0.273} & 0.258 & 0.443 & 0.129 & 0.251 \\
Ours & \textbf{24.80} & \textbf{19.62} & \textbf{0.168} & \textbf{0.296} & \textbf{0.291} & \textbf{0.488} & \textbf{0.147} & \textbf{0.278} \\
Improve & +28.5\% & +11.2\% & +15.1\% & +8.4\% & +0.0\% & +4.1\% & +8.9\% & +5.7\% \\
\bottomrule
\end{tabular*}
\caption{Comparison results of the proposed method against baselines on core downstream tasks, covering Budget and Amazon Reviews across three domains. C, B, E denote Clothing, Books, and Electronics respectively. The best result in each column is bolded and the second-best is underlined. Improve denotes the relative gain of Ours over the strongest baseline.}
\label{tab:core-results}
\end{table*}

\begin{table*}[ht]
\centering
\footnotesize
\renewcommand{\arraystretch}{1.10}
\begin{tabular*}{\textwidth}{l@{\extracolsep{\fill}}rrrrrrrr}
\toprule
Method & \textbf{Overall} & Pref-Rec & Recall-Reason & New-Ideas & Pref-Evol & Recall-User & Gen-New & Recall-Facts \\
\midrule
A-MEM & 34.80 & 40.00 & 36.36 & \underline{26.88} & 35.25 & 35.66 & 38.60 & 29.41 \\
Mem0 & 43.12 & 46.67 & 77.10 & 19.35 & 45.32 & 36.95 & 28.65 & 41.18 \\
LightMem & 44.82 & 37.58 & 82.15 & 14.70 & 50.36 & 48.58 & 14.62 & 43.14 \\
DeltaMem & 55.52 & 64.24 & 82.83 & 20.43 & 50.84 & 57.36 & 59.65 & 70.59 \\
DeltaMem-RL & 60.10 & \underline{69.70} & 82.49 & \textbf{34.77} & 56.35 & 57.11 & \underline{64.91} & \underline{74.51} \\
Ours & \underline{63.67} & 65.45 & \underline{87.88} & 10.75 & \underline{69.06} & \underline{65.12} & \textbf{87.72} & 70.59 \\
Ours+ & \textbf{70.97} & \textbf{76.36} & \textbf{89.90} & 16.13 & \textbf{75.54} & \textbf{80.62} & \textbf{87.72} & \textbf{76.47} \\
\bottomrule
\end{tabular*}
\caption{Comparison results of the proposed method against memory management baselines on PersonaMem. The table reports overall accuracy and seven dialogue memory subtasks. The best result in each column is bolded and the second-best is underlined.}
\label{tab:personamem-results}
\end{table*}

As shown in Table~\ref{tab:core-results}, we compared the proposed method with BLUE, BUMP, and LettinGo on two downstream tasks: recommendation and budget prediction. The results demonstrate that the proposed method achieves substantial improvements on the Budget task and attains the best or tied-best performance across all three domains of Amazon Reviews.

Compared to BLUE, BUMP, and LettinGo, the proposed method more accurately maps downstream feedback to specific memory content through adaptive dimension design and fine-grained attribution, thereby retaining information more effectively for task-relevant decision-making. On the Budget task, six-class accuracy improves from 19.30 to 24.80 and F1 from 17.64 to 19.62, indicating that the method can more effectively identify key factors associated with budget changes under class-imbalanced conditions. For instance, on Clothing of Amazon Reviews, NDCG@10/Recall@10 increases from 0.146/0.273 to 0.168/0.296, suggesting that the generated memories preserve user preferences more accurately and consistently improve ranking quality and recall.

As shown in Table~\ref{tab:personamem-results}, we compared the proposed method with multiple memory management baselines on PersonaMem. The evaluation covers preference recommendation, reasoning recall, new ideas, preference evolution, user fact recall, new-scenario generalization, and factual detail recall. In the table, Ours denotes the 4B-parameter version and Ours+ denotes the 35B-parameter version. Experimental results show that the proposed method achieves an overall accuracy of 63.67 at the 4B scale, surpassing the strongest baseline DeltaMem-RL (60.10). At the 35B scale, this metric further rises to 70.97, demonstrating performance gains.

The sub-task results in Table~\ref{tab:personamem-results} show that Ours outperforms all baselines on four of seven subtasks, and Ours+ on six of seven. Notable improvements at 4B are observed on Recall-Reason, Recall-User, Pref-Evol, and Gen-New, suggesting consistent gains across fact retrieval, preference evolution, and new-scenario generalization. This indicates that fine-grained attribution combined with downstream-feedback-driven memory optimization can more effectively filter and retain memory content useful for the task. On the New-Ideas task, the relatively lower performance may be attributed to the fact that this task relies more on divergent association of weakly related information, whereas the proposed method tends to preserve verifiable and attributable content, which partly limits the creative benefits of long-tail information.

\subsection{Ablation Study}

\begin{table}[t]
\centering
\footnotesize
\begin{tabular*}{\columnwidth}{l@{\extracolsep{\fill}}cccc}
\toprule
& \multicolumn{2}{c}{Budget} & \multicolumn{2}{c}{Clothing} \\
\cmidrule(lr){2-3}\cmidrule(lr){4-5}
Method & Accuracy & F1 & N@10 & R@10 \\
\midrule
w/o Task Rwd. & 20.30 & 17.10 & 0.158 & 0.276 \\
w/o Credit & 22.00 & \underline{19.25} & 0.163 & 0.286 \\
w/o Dim Rwd. & 22.70 & 17.35 & 0.159 & 0.282 \\
w/o Ext. Dims & \underline{24.10} & 18.30 & \underline{0.165} & \textbf{0.297} \\
Full Method & \textbf{24.80} & \textbf{19.62} & \textbf{0.168} & \underline{0.296} \\
\bottomrule
\end{tabular*}
\caption{Ablation results on Budget prediction and Amazon Clothing recommendation. Each variant is independently retrained without one component.}
\label{tab:budget-ablation}
\end{table}

To analyze the contribution of each module, we conducted ablation experiments on Budget and Amazon Clothing. The components removed in these experiments are the downstream task reward, fine-grained credit assignment, dimension setting reward, and adaptive extended dimensions. As shown in Table~\ref{tab:budget-ablation}, removing the task reward causes the largest performance drop on both datasets, indicating that verifiable task utility is the core signal for aligning memory content with downstream objectives. Removing fine-grained credit assignment or the dimension setting reward leads to moderate degradation, suggesting that dimension-level attribution and structural supervision jointly help identify task-relevant content. Retraining without extended dimensions lowers Budget accuracy only from 24.80 to 24.10 and slightly improves Clothing R@10 from 0.296 to 0.297, suggesting that the base dimensions compensate once the model is retrained. Figure~\ref{fig:parameter-sensitivity-budget}(b) shows that, for a model trained with two extended dimensions, Budget accuracy is 21.20 when both dimensions are removed at inference. The model may then generate memories that omit some input-specific information it learned to encode in the extended dimensions during training. The two settings therefore measure different effects.

\begin{figure}[t]
\centering
\includegraphics[width=\columnwidth]{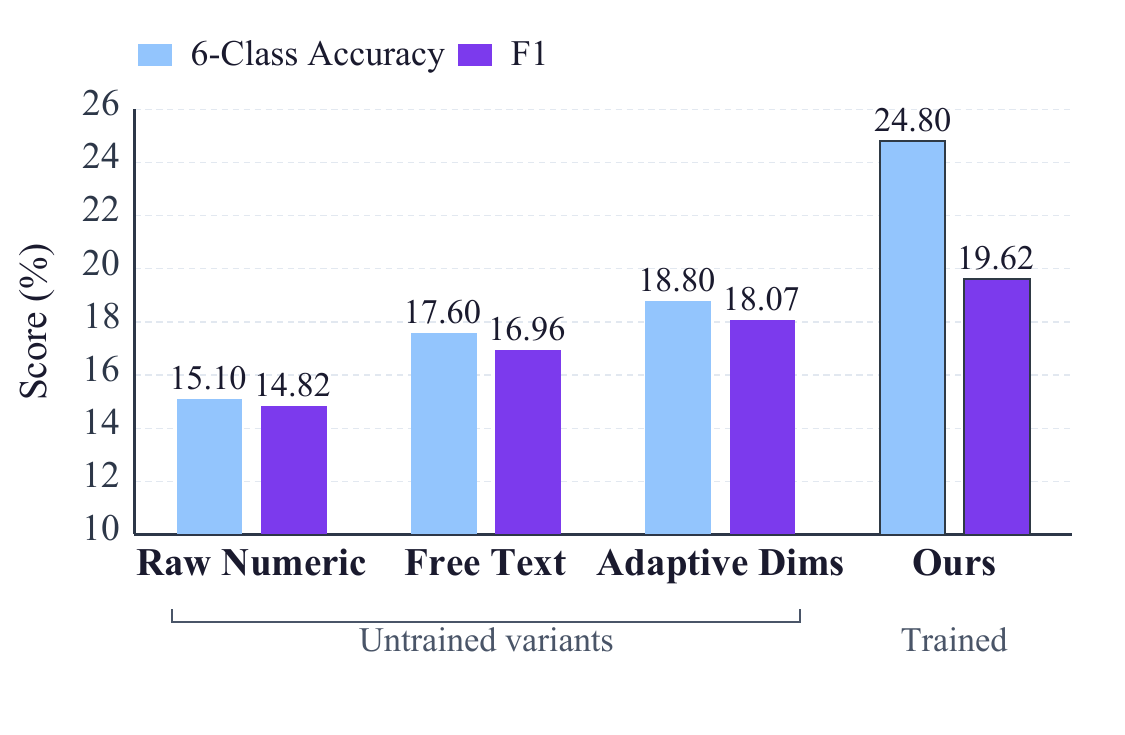}
\caption{Effect of structured memory modeling and downstream reward training on Budget prediction.}
\label{fig:budget-representation-ablation}
\end{figure}

Figure~\ref{fig:budget-representation-ablation} further verifies the role of structured memory modeling and downstream reward training. Converting raw numerical features into free text improves accuracy and F1 from 15.10/14.82 to 17.60/16.96, indicating that textual representations provide additional semantic information. Introducing the adaptive dimension structure further raises the metrics to 18.80/18.07, suggesting that structured memory enables more consistent task-relevant representations. After downstream verifiable reward training, accuracy and F1 reach 24.80/19.62, the largest accuracy increment across the three stages, showing that gains mainly come from combining structured memory with task-driven learning.

\subsection{Generalization and Transfer Evaluation}

To verify the cross-benchmark transferability of the learned memory generation policy, we evaluated the model trained solely on PersonaMem on two unseen memory benchmarks. LoCoMo focuses on open-domain question answering over long conversations, while HaluMem targets hallucination-robust memory extraction and question answering. No training samples from the target benchmarks are used for parameter updates or dimension pool construction during evaluation. As shown in Tables~\ref{tab:locomo-generalization} and~\ref{tab:halumem-generalization}, both variants achieve competitive results on LoCoMo and HaluMem.

\begin{table}[t]
\centering
\footnotesize
\renewcommand{\arraystretch}{1.10}
\begin{tabular*}{\columnwidth}{l@{\extracolsep{\fill}}rrr}
\toprule
Method & BLEU-1 & F1 & LLM-as-Judge \\
\midrule
A-MEM & 8.81 & 9.22 & 18.85 \\
Mem0 & 18.19 & 23.34 & 40.62 \\
LightMem & 19.38 & 24.77 & 44.79 \\
DeltaMem & 19.81 & 25.52 & 47.92 \\
DeltaMem-RL & 19.97 & 26.46 & 51.04 \\
Ours & \underline{22.85} & \underline{28.64} & \underline{52.08} \\
Ours+ & \textbf{26.61} & \textbf{32.36} & \textbf{55.21} \\
\bottomrule
\end{tabular*}
\caption{Generalization evaluation on LoCoMo open-domain question answering. The table reports BLEU-1, F1, and LLM-as-Judge scores. The best result in each column is bolded and the second-best is underlined.}
\label{tab:locomo-generalization}
\end{table}

\begin{table}[t]
\centering
\footnotesize
\renewcommand{\arraystretch}{1.10}
\begin{tabular*}{\columnwidth}{l@{\extracolsep{\fill}}rr}
\toprule
Method & Memory Extraction & QA \\
\midrule
A-MEM & 59.80 & 51.75 \\
Mem0 & 57.31 & 53.02 \\
LightMem & 70.80 & 58.38 \\
DeltaMem & 65.06 & 60.14 \\
DeltaMem-RL & \underline{79.57} & \underline{65.62} \\
Ours & 79.09 & 65.21 \\
Ours+ & \textbf{82.81} & \textbf{69.28} \\
\bottomrule
\end{tabular*}
\caption{Generalization evaluation on HaluMem. The table reports memory extraction scores and question answering accuracy. The best result in each column is bolded and the second-best is underlined.}
\label{tab:halumem-generalization}
\end{table}

The LoCoMo results demonstrate transferability in long-conversation question answering. At the 4B scale, the proposed method achieves 22.85 BLEU-1, 28.64 F1, and an LLM-as-Judge score of 52.08. At the 35B scale, it reaches 26.61 BLEU-1 and 32.36 F1, with an LLM-as-Judge score of 55.21, suggesting that the compressed memories retain information useful for downstream question answering over long dialogue histories. On HaluMem, Ours+ scores higher than Ours on both metrics under the same memory budget, reaching 82.81\% in memory extraction and 69.28\% QA accuracy. Both benchmarks confirm transferability in long-range evidence preservation and factual memory utilization.

Additionally, we evaluated the memory generated by the trained model in an unseen industrial advertiser acquisition copywriting scenario. The online experiment ran for 14 days with a 50/50 A/B split by merchant ID, comprising 740K merchants per group. The control group produces promotional messages from raw merchant facts, while the treatment group augments the same facts with the generated merchant memory. Both groups use the same copywriting model, prompts, and sending rules, so the only difference is the memory context. Using the generated memory achieves a 3.3\% relative improvement in copy click-through rate, with a 95\% CI: [1.26\%, 5.42\%], showing that the learned adaptive dimension-attribution memory generalizes beyond standard evaluation tasks to real open-ended content generation.

\subsection{Parameter Sensitivity Analysis}

\begin{figure}[t]
\centering
\includegraphics[width=\columnwidth]{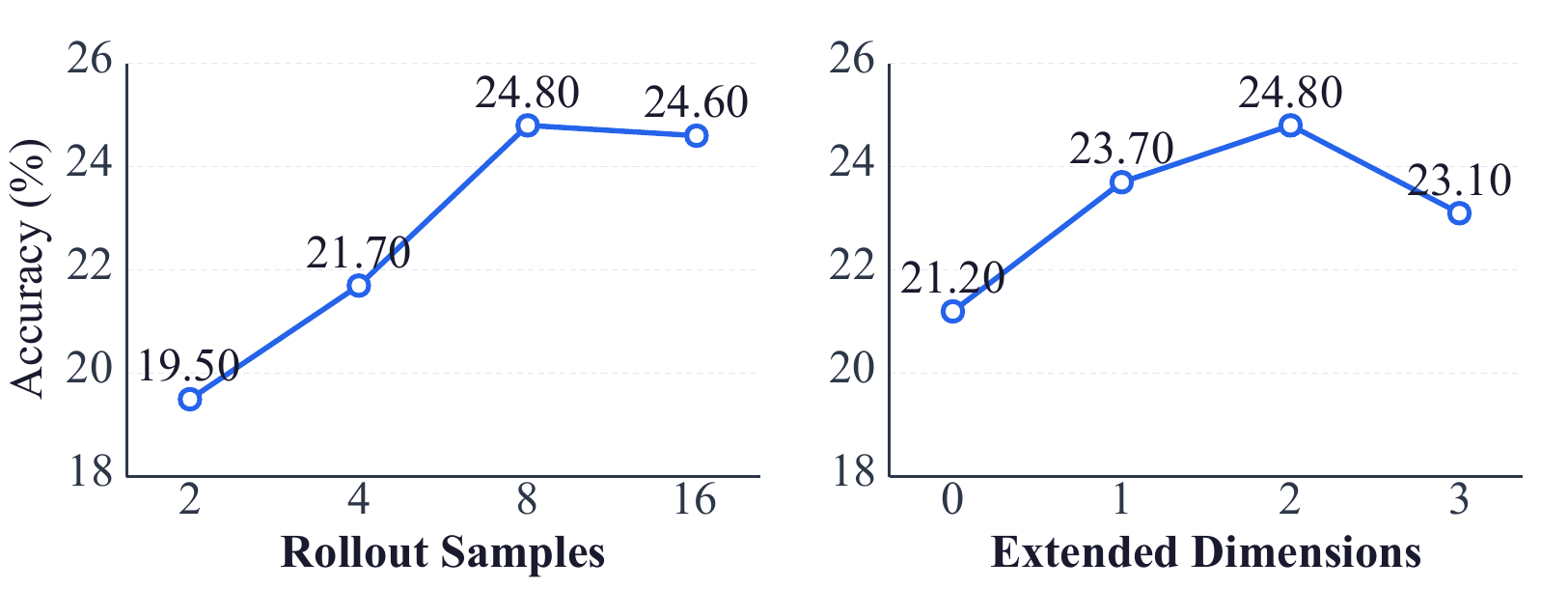}
{\small (a) Rollout samples per prompt. \quad (b) Extended dimensions.\par}
\caption{Parameter sensitivity on Budget prediction. (a) varies the GRPO rollout sample size. (b) varies the number of extended dimensions used at inference on a single model trained with the default two.}
\label{fig:parameter-sensitivity-budget}
\end{figure}

To assess key hyperparameter effects, we analyzed how rollout sample size and extended dimension count affect six-class accuracy on Budget. As shown in Figure~\ref{fig:parameter-sensitivity-budget}(a), six-class accuracy rises when the number of rollouts per prompt increases from 2 to 4, and rises further when that number increases from 4 to 8. Doubling the number of rollouts from 8 to 16 yields slightly lower accuracy than with 8 rollouts per prompt. For extended dimensions, removing them substantially reduces accuracy, while a small number improves performance by capturing input-specific information beyond the preset pool. However, too many weaken structural constraints and introduce redundancy. Overall, the highest observed accuracy occurs at an intermediate setting in both the training and inference sweeps.

\section{Conclusion}

Our generative memory alignment method learns \textit{what to remember} from verifiable rewards derived from downstream task outcomes. The method converts task utility into fine-grained training signals through a dimension-adaptive representation and fine-grained reward attribution to optimize generated memory. The method achieves competitive results on the public benchmarks we evaluated. In an online experiment on an unseen copywriting task for advertiser acquisition, using the generated memory improved click-through rate by 3.3\% relative to the control group. Future work will extend the alignment framework to novelty-oriented generation, where memory helps generate new ideas while preserving existing preferences.


\section*{Acknowledgments}
This work was supported by Alibaba Group through Alibaba Research Intern Program.

\bibliography{references}

\clearpage
\appendix
\setcounter{secnumdepth}{2}
\section{Dataset Details}
\label{app:a}

\subsection{Budget Task Definition and Dataset Details}

\paragraph{Task Definition.}
The Budget dataset is constructed from a large-scale e-commerce advertising platform for merchant budget change prediction. Each sample consists of a structured merchant factual profile and the cumulative advertising budget over the past 7 days. The task is to predict the budget change level for the next 7 days, measured by the relative rate \(\delta = (B_{\text{after}} - B_{\text{before}}) / B_{\text{before}}\), where \(B_{\text{before}}\) and \(B_{\text{after}}\) denote cumulative budgets in the past and future 7-day windows respectively. The label space combines direction, increase or decrease, with magnitude, small, medium, or large, yielding six classes.

\paragraph{Dataset Details.}
Labels are derived from daily budget snapshots. Samples with no budget change within the 7-day window represent approximately 94\% of merchants. We exclude these samples to focus on actual adjustments. Magnitude bins use the 1/3 and 2/3 quantiles of relative changes within each direction: 7.5\% and 30.6\% for increases, 11.6\% and 37.5\% for decreases. These quantiles remain stable across three consecutive daily snapshots. The three magnitude bins are approximately balanced within each direction, while increases and decreases constitute roughly 36\% and 64\% of samples respectively, motivating Weighted F1 alongside six-class accuracy.

Input features cover 19 groups of merchant facts spanning basic information, business and traffic status, advertising behavior, and audience preferences. Each group is stored as a nested structured object, with an average of 362 fields and 6,362 characters per sample. This requires compressing heterogeneous numerical and categorical facts into decision-relevant memory representations.

The dataset contains 500 samples for training and validation and 1,000 test samples obtained via stratified sampling with a fixed random seed. Both splits preserve the original label distribution with strictly disjoint merchant sets. All input features precede the label window, ensuring no future information leakage. During testing, all model parameters are fixed from the training phase. No hyperparameter tuning or model selection is performed on the test set.

\subsection{Public Dataset Usage Details}

\paragraph{Amazon Reviews.}
We use the Clothing, Books, and Electronics domains from the Amazon Reviews 2023 dataset for recommendation ranking evaluation, following the ranking protocol of BLUE~\cite{blue2026}. Specifically, we adopt the last-item-out split after 5-core filtering, retaining only users with 20 to 1,000 interactions, and selecting fixed subsets via deterministic hash-based sampling for training and testing. The memory generation policy is trained exclusively on the Clothing domain and evaluated across all three domains: Clothing, Books, and Electronics. No hyperparameter tuning or prompt engineering is performed based on test data from any domain. Each test sample consists of one ground-truth item and 99 randomly sampled negative items that the user has not interacted with. We rank candidate items by cosine similarity between the user representation and item embeddings from a frozen model. We report NDCG@10 and Recall@10.

\paragraph{PersonaMem.}
We evaluate dialogue memory on the 32K-token benchmark of PersonaMem-v1, which comprises long-term multi-turn dialogue histories of 20 users and 589 questions spanning seven subtask categories: preference recommendation, reason recall, new-scenario generalization, preference evolution tracking, user fact recall, creative association, and factual detail recall. This evaluation version follows the protocol of DeltaMem~\cite{zhang2026deltamem}. PersonaMem-v1 provides no official training split. We therefore train the dialogue memory generator solely on the official training split of PersonaMem-v2 and transfer it to PersonaMem-v1 without further training. We report per-subtask accuracy and weighted overall accuracy.

\paragraph{HaluMem.}
We use the Medium subset of HaluMem for cross-benchmark generalization evaluation. This subset contains 20 users, averaging approximately 69 dialogue sessions and 160,000 tokens of dialogue per user, comprising 3,467 evaluation questions. These questions cover six categories: basic fact recall, memory conflict detection, memory boundary judgment, generalization and application, multi-hop inference, and dynamic update, and are designed to assess hallucination robustness of memory systems. Neither the model parameters nor the dimension pool are adjusted using any information from this dataset. We use LLM-as-Judge to compute memory extraction scores and QA accuracy, both reported as percentages.

\paragraph{LoCoMo.}
We use LoCoMo for cross-benchmark generalization evaluation and take baseline scores from the open-domain results reported by DeltaMem~\cite{zhang2026deltamem}. This dataset contains 10 long conversations with 1,986 questions in total, spanning five question types: single-hop, multi-hop, open-domain, temporal reasoning, and adversarial. To assess the generalization capability of the proposed method, we select open-domain questions as the primary evaluation target. This category does not rely on precise factual localization but instead examines the comprehensive understanding and generation capacity of memory. As with HaluMem, neither the model parameters nor the dimension pool are adjusted using any information from this dataset, and evaluation is conducted purely as a zero-shot transfer from the PersonaMem-trained policy. Evaluation metrics are BLEU-1, F1, and LLM-as-Judge score.

\section{Implementation Details}
\label{app:b}

\subsection{Baseline Implementation Details}

\paragraph{BLUE.}
For Amazon Reviews, we report results from the original BLUE paper. In those experiments, BLUE optimizes its memory generation model via GRPO with a bidirectional InfoNCE contrastive reward. The user-to-item direction pulls the user embedding closer to the positive item while pushing it away from negatives, and the item-to-user direction separates the target item from other users. The embedding model is Qwen3-Embedding-0.6B. Training uses a sampling temperature of 1.0 with 8 rollouts per user and 128 negative items per positive. The KL coefficient is 0.01, and training runs for one epoch. At inference, the profile generation temperature is 0.7. For recommendation, BLUE ranks one ground-truth item and 99 random negatives by cosine similarity and reports NDCG@10 and Recall@10. For Budget, we retain GRPO and replace BLUE’s embedding alignment objective with downstream budget prediction feedback.

\paragraph{BUMP.}
BUMP uses Qwen3-4B as both the memory generation model and the ranking judge, trained via GRPO with a self-supervised bidirectional ranking reward. The forward reward measures the profile's ranking quality over held-out items, and the backward reward measures the held-out items' retrieval quality over the profile. The judge model performs ranking. Training uses 8 rollouts per prompt and 8 in-batch negative users. Results are averaged over 2 random presentation orders to mitigate position bias. An exponential length penalty is applied to profiles exceeding 300 tokens. The learning rate is 1e-5, the warmup ratio is 0.05, the KL coefficient is 0.01, and training runs for 2 epochs. On the Budget dataset, the ranking judge is replaced with downstream budget prediction accuracy as the reward signal, with all other configurations unchanged.

\paragraph{LettinGo.}
LettinGo uses Qwen3-4B as the memory generation model, optimized via DPO preference learning. For each user, 10 candidate profiles are generated from the interaction history at a sampling temperature of 1.0. Each candidate is fed to the downstream task model for prediction. Profiles yielding correct predictions are labeled as preferred, and incorrect ones as rejected. All possible preferred-rejected pairs are constructed for DPO training. Training uses LoRA with rank 16, alpha 32, and dropout 0.05. On Amazon Reviews, a prediction is deemed correct when the target item ranks within the top 10. On the Budget dataset, a prediction is correct when the predicted six-class label matches the ground truth.

\paragraph{Memory Management Methods.}
A-MEM, Mem0, and LightMem manage user information through distinct extraction, organization, and update strategies at inference time without training a memory generation model. The retrieval depth, answer model, and scoring procedure described below apply only to experiments conducted in this study. Scores cited from prior work retain their original evaluation protocols. Our training-free reruns on PersonaMem and LoCoMo use GPT-4o-mini for memory management and answer generation, Qwen3-Embedding-0.6B for embeddings, ChromaDB for storage, and top-5 retrieval per query. A-MEM constructs structured memory notes with keywords and semantic links for each dialogue segment, dynamically updating the memory bank via embedding retrieval and memory evolution. Mem0 maintains long-term user memory with task-conditioned retrieval. LightMem reduces long-history processing cost through lightweight pre-compression and selection. Both reported DeltaMem variants use Qwen3-4B as the memory management backbone. DeltaMem is training-free, whereas DeltaMem-RL uses GRPO with a reward combining format and retrieval terms with a soft F1 term for memory state transitions.

\subsection{Proposed Method Implementation Details}

\begin{algorithm}[ht!]
\scriptsize
\caption{Dimension-Adaptive Memory GRPO Training}
\label{alg:training}
\begin{algorithmic}[1]
\REQUIRE Training data $\mathcal{D}$, policy $\pi_\theta$, reference policy $\pi_{\mathrm{ref}}$, task utility $R$, dimension evaluator $J_{\mathrm{dim}}$
\ENSURE Optimized policy $\pi_\theta$
\FOR{each training step}
    \STATE Sample $B$ prompts $\{x_1, \dots, x_B\}$ from $\mathcal{D}$
    \FOR{each prompt $x_j$ with context $C$ and task $\tau_l$}
        \STATE \textit{// Phase 1: Structured Memory Sampling}
        \STATE Sample $G$ candidates $\{M_i\}_{i=1}^{G} \sim \pi_\theta(\cdot \mid x_j)$
        \STATE Each $M_i = \{(d_k,c_k)\}_{k=1}^{K_i}$ has declaration $\mathcal{S}_i$
        \STATE \textit{// Phase 2: Sample-Level Composite Reward}
        \FOR{each $M_i$}
            \STATE $r_{\mathrm{task},i} \gets R(M_i,\tau_l)$
            \STATE $r_{\mathrm{dim},i} \gets J_{\mathrm{dim}}(C,\tau_l,\mathcal{S}_i)$
            \STATE $r_i \gets w_1 r_{\mathrm{task},i} + w_2 r_{\mathrm{dim},i}$
        \ENDFOR
        \IF{all rewards in the group are equal}
            \STATE $A_i \gets 0$ for all $i$
        \ELSE
            \STATE Normalize $\{r_i\}_{i=1}^G$ within the group to obtain $\{A_i\}_{i=1}^G$
        \ENDIF
        \STATE \textit{// Phase 3: Content-Level Credit Assignment}
        \FOR{each $M_i$}
            \STATE $\mathcal{U}_i \gets \emptyset$
            \IF{the downstream model is an LLM}
                \STATE $y_i \gets$ downstream response for $M_i$ and $\tau_l$
                \STATE $\mathcal{U}_i \gets \texttt{used\_dimensions}(y_i)\cap\{d_k\mid(d_k,c_k)\in M_i\}$
            \ELSE
                \FOR{each $d_k\in\mathcal{S}_i$}
                    \STATE $M_i^{-k}\gets M_i\setminus d_k$
                    \IF{$\mathrm{render}(M_i^{-k})$ is empty}
                        \STATE $\mathcal{U}_i\gets\mathcal{U}_i\cup\{d_k\}$
                    \ELSIF{$R(M_i^{-k},\tau_l)<r_{\mathrm{task},i}$}
                        \STATE $\mathcal{U}_i\gets\mathcal{U}_i\cup\{d_k\}$
                    \ENDIF
                \ENDFOR
            \ENDIF
            \STATE Let $t$ index valid generated positions before credit masking
            \STATE $\tilde{m}_{i,t}\gets\mathbf{1}\bigl[t\in I_i^{\mathrm{sel}}\cup{\textstyle\bigcup\nolimits_{d_k\in\mathcal{U}_i}} I_i(d_k)\bigr]$ for all $t$
            \STATE $m_{i,t}\gets\tilde{m}_{i,t}$ for all $t$
            \IF{counterfactual credit and $A_i<0$}
                \STATE $m_{i,t}\gets 1-\tilde{m}_{i,t}$ for all $t$
            \ENDIF
            \STATE $n_i\gets\sum_t m_{i,t}$
        \ENDFOR
    \ENDFOR
    \STATE \textit{// Phase 4: Masked GRPO Update}
    \STATE Compute $\rho_{i,t}$ as the ratio of current to rollout-time token probabilities
    \STATE Compute KL terms $D_{i,t}$ to the reference policy $\pi_{\mathrm{ref}}$
    \STATE $\hat{\rho}_{i,t}\gets\mathrm{clip}(\rho_{i,t},1-\epsilon,1+\epsilon)$
    \STATE If enabled, clip advantages for the loss: $A_i\gets\mathrm{clip}(A_i,-c_{\mathrm{adv}},c_{\mathrm{adv}})$
    \STATE \textit{// Expectation over prompt groups}
    \STATE $\mathcal{L}\gets-\mathbb{E}\!\bigl[\sum_{i:n_i>0}\sum_t\frac{m_{i,t}}{Gn_i}\bigl(\min(\rho_{i,t}A_i,\hat{\rho}_{i,t}A_i)-\beta D_{i,t}\bigr)\bigr]$
    \STATE Update $\theta$ using $\nabla_\theta\mathcal{L}$
\ENDFOR
\end{algorithmic}
\end{algorithm}

\begin{table}[ht!]
\centering
\footnotesize
\renewcommand{\arraystretch}{1.05}
\setlength{\tabcolsep}{12pt}
\begin{tabular}{@{\hspace{1em}}ll@{\hspace{1em}}}
\toprule
Hyperparameter & Value \\
\midrule
LoRA rank / alpha / dropout & 16 / 32 / 0.05 \\
Learning rate & 1e-6 \\
Weight decay & 0.01 \\
Per-device batch size & 4 \\
Gradient accumulation & 4 \\
Training steps & 200 \\
Rollout samples per prompt ($G$) & 8 \\
Sampling temperature / top-$p$ & 0.7 / 0.9 \\
Clip ratio ($\epsilon$) / advantage clip ($c_{\mathrm{adv}}$) & 0.2 / 2.0 \\
Reward weights ($w_1$ / $w_2$) & 0.7 / 0.3 \\
KL coefficient $\beta$ & 0.01 \\
\bottomrule
\end{tabular}
\caption{Training hyperparameters of the proposed method.}
\label{tab:hyperparameters}
\end{table}

The memory generation model is Qwen3-4B, fine-tuned with LoRA for parameter efficiency. Training is conducted on 16 GPUs, each with 96 GB VRAM, using a cosine learning rate schedule with a warmup ratio of 0.1. Taking the Amazon Reviews recommendation task as an example, at each training step the model samples 8 candidate structured memories per input prompt. Each memory consists of base dimensions selected from the candidate dimension pool and dimensions adaptively extended by the model. The candidate pool contains 8 domain-generic base dimensions such as category affinity and price sensitivity, constructed by an LLM summarizing domain-generic priors from training data. The pool is shared across all e-commerce domains and is not tailored to any specific test domain. The model may add up to 2 extended dimensions based on input evidence, and each memory contains at most 9 dimensions.

The composite reward combines the downstream task reward and the dimension setting reward. On the Amazon task, the downstream task reward is computed by the frozen Qwen3-Embedding-0.6B model, which ranks candidate items by cosine similarity against the generated memory and yields NDCG@10 as the reward value. On the Budget task, the six-class prediction accuracy serves as the reward value. The dimension setting reward is assessed by Qwen3.6-35B-A3B, which evaluates the selected dimension set on task relevance, evidence coverage, and non-redundancy. Both rewards are normalized to $[0,1]$ before weighting: the judge outputs an integer score from 0 to 10 rescaled by score/10, and the dialogue task reward is the binary correctness of the multiple-choice option. The two rewards are summed with weights of 0.7 and 0.3, and the result is normalized within each group of 8 candidate memories to obtain the advantage estimate. The advantage depends only on the composite reward and is independent of the subsequent credit mask.

Content-level credit assignment adopts different strategies depending on the downstream model type. For Budget prediction and dialogue memory tasks where the downstream model is an LLM, dependency-declaration credit assignment is used, where the downstream model reports the memory dimensions it relied on via a structured output field. For Amazon Reviews, we use dimension-counterfactual credit assignment with a frozen embedding model. A dimension receives credit if removing its content reduces task utility or leaves the rendered memory empty. Since embedding encoding completes at millisecond scale, the total overhead of per-dimension evaluation is negligible.

For the base mask, $I_i^{\mathrm{sel}}$ indexes tokens overlapping selection declarations or dimension keys, and $I_i(d_k)$ indexes tokens overlapping the content of $d_k$. Under declaration credit the base mask applies for both advantage signs, so the tokens selected by the base mask receive signed updates. Under counterfactual credit the base mask is inverted on below-mean samples, excluding selection and contributing tokens from this sample's masked loss while negative updates target non-contributing content. Only token positions with mask value 1 enter the masked objective. For a nonempty final mask, the token sum is normalized by its active token count $n_i$. A sample with no active tokens contributes zero to the masked objective.

The direction rule differs by channel because the two credit signals carry different semantics. Declaration uses the downstream model's reported dependencies to select content for negative updates on below-mean samples. Counterfactual flags dimensions whose removal reduces utility, a positive-contribution signal, so on below-mean samples that content is protected and the negative update is redirected to non-contributing content as a pruning pressure. The group-normalized advantage sets the sign of the policy-gradient signal. The downstream task term carries the larger weight in the composite reward. Identical rewards within a group yield zero advantage and no group policy-gradient contribution, avoiding noise when the rewards do not distinguish candidates. Algorithm~\ref{alg:training} outlines a training step. Table~\ref{tab:hyperparameters} lists the training hyperparameters.

\begin{table*}[t]
\centering
\footnotesize
\renewcommand{\arraystretch}{1.10}
\setlength{\tabcolsep}{4.5pt}
\begin{tabular*}{\textwidth}{l@{\extracolsep{\fill}}rrrrrr}
\toprule
& \multicolumn{2}{c}{Clothing} & \multicolumn{2}{c}{Books} & \multicolumn{2}{c}{Electronics} \\
\cmidrule(lr){2-3}\cmidrule(lr){4-5}\cmidrule(lr){6-7}
Method & NDCG@10 & Recall@10 & NDCG@10 & Recall@10 & NDCG@10 & Recall@10 \\
\midrule
BLUE & 0.143 & 0.266 & \textbf{0.291} & 0.466 & 0.130 & 0.250 \\
BUMP & 0.140 & 0.264 & \underline{0.274} & \underline{0.469} & \underline{0.135} & \underline{0.263} \\
LettinGo & \underline{0.146} & \underline{0.273} & 0.258 & 0.443 & 0.129 & 0.251 \\
Ours & \textbf{0.168} & \textbf{0.296} & \textbf{0.291} & \textbf{0.488} & \textbf{0.147} & \textbf{0.278} \\
Improve & +15.1\% & +8.4\% & +0.0\% & +4.1\% & +8.9\% & +5.7\% \\
\midrule
10H+BLUE & \underline{0.173} & \underline{0.306} & \textbf{0.329} & \underline{0.516} & 0.143 & 0.267 \\
10H+BUMP & 0.165 & 0.303 & 0.306 & 0.501 & \underline{0.158} & \underline{0.289} \\
10H+LettinGo & 0.164 & 0.297 & 0.291 & 0.481 & 0.156 & 0.284 \\
10H+Ours & \textbf{0.186} & \textbf{0.319} & \underline{0.327} & \textbf{0.532} & \textbf{0.168} & \textbf{0.308} \\
Improve & +7.5\% & +4.2\% & -0.6\% & +3.1\% & +6.3\% & +6.6\% \\
\bottomrule
\end{tabular*}
    \caption{Recommendation performance on Amazon Reviews across three domains, where the model is trained on Clothing and evaluated on all three domains. The upper half reports results with profile-only input, while the lower half appends the most recent 10 interactions to the profile as additional input, denoted by the 10H+ prefix. Within each half, the best result per column is bolded and the second-best is underlined independently. Improve denotes the relative improvement of the proposed method over the strongest baseline within each half.}
\label{tab:amazon-profile-history}
\end{table*}

On PersonaMem, the preceding dialogue history for a single question can exceed 26{,}000 tokens. We apply a query-aware history selection strategy with a 40{,}000-character budget. Histories within the budget are kept intact. Otherwise, the latest 10 turns are retained, and earlier turns are greedily selected by BM25 relevance to the current query until the character budget is exhausted. Selected turns are restored to chronological order before being fed to the memory generator. The same selection procedure and parameters are used in both training and evaluation. For long-dialogue evaluation, we use chunk-then-merge on LoCoMo when the dialogue history exceeds the per-call input budget and accumulate chunk memories on HaluMem. The memory generator produces a local structured memory for each chunk. On LoCoMo, we split the history at session boundaries into chunks of approximately 12{,}000 tokens and merge all chunk memories in one pass with an output limit of 8{,}192 tokens. On HaluMem, the new dialogue of each session is split into chunks under a fixed character budget. We accumulate chunk memories across sessions by appending new entries and removing duplicates deterministically. To limit the amount of memory available at evaluation, we retain only the longest suffix of non-empty lines that fits within 1,024 tokens for each session’s accumulated memory. This limit can discard entries that support questions about earlier sessions.

\section{Additional Comparison Experiments}
\label{app:c}

\subsection{Amazon Comparison Experiments}

Table~\ref{tab:amazon-profile-history} reports results for the proposed method when recent interaction history is appended to profile input. With the most recent 10 interactions included, the proposed method achieves the best performance on five of six metrics. Relative to the strongest baseline for each metric, the largest gain is 7.5\% on Clothing NDCG@10. Electronics is the only domain where both metrics improve by more than 6\%, with gains of 6.3\% in NDCG@10 and 6.6\% in Recall@10. On Books, the proposed method trails 10H+BLUE by 0.6\% in NDCG@10, scoring 0.327 versus 0.329, but outperforms the strongest Recall@10 baseline by 3.1\%. Compared to the profile-only setting, improvement margins mostly narrow because recent history partially compensates for weaker memory representations in baselines. Nevertheless, the proposed method matches or exceeds all baselines on 11 of the 12 metric and setting combinations, the sole exception being Books NDCG@10 under the 10H setting, confirming that downstream-verifiable reward optimization yields robust benefits regardless of contextual richness.

\section{Additional Ablation Analysis}
\label{app:d}

\subsection{Dimension Attribution Ablation}

We compare three credit attribution variants on Amazon Clothing. Counterfactual credit uses leave-one-out evaluation to identify effective dimensions for the base mask. The direction rule determines the final mask used in the loss. Random credit provides a count-matched control, and inverse credit serves as a negative control. As shown in Table~\ref{tab:credit-ablation}, in the profile-only setting, NDCG@10 is 0.168 for counterfactual credit, 0.159 for random credit, and 0.151 for inverse credit. The same ordering holds for Recall@10 and when the most recent 10 interactions are appended.

\begin{table}[!htb]
    \centering
    \setlength{\tabcolsep}{5pt}
    \renewcommand{\arraystretch}{1.35}
    \begin{tabular*}{\linewidth}{@{\hspace{6pt}}@{\extracolsep{\fill}}llcc@{\hspace{6pt}}}
        \toprule
        Setting & Method & N@10 & R@10 \\
        \midrule
        \mbox{Profile-only} & Random & 0.159 & 0.271 \\
        & Inverse & 0.151 & 0.268 \\
        & Counterfactual (Full) & \textbf{0.168} & \textbf{0.296} \\
        \midrule
        \mbox{Profile+10H} & Random & 0.183 & 0.309 \\
        & Inverse & 0.175 & 0.298 \\
        & Counterfactual (Full) & \textbf{0.186} & \textbf{0.319} \\
        \bottomrule
    \end{tabular*}
    \caption{Content-level credit attribution ablation results on Amazon Clothing.}
    \label{tab:credit-ablation}
\end{table}

\subsection{Component Ablation on PersonaMem}

\begin{table*}[t!]
    \centering
    \footnotesize
    \renewcommand{\arraystretch}{1.10}
    \setlength{\tabcolsep}{4.5pt}
    \begin{tabular*}{\textwidth}{@{\hspace{6pt}}l@{\extracolsep{\fill}}cccccccc@{\hspace{6pt}}}
        \toprule
        Method & \textbf{Overall} & Pref-Rec & Recall-Reason & New-Ideas & Pref-Evol & Recall-User & Gen-New & Recall-Facts \\
        \midrule
        w/o Task Rwd. & 69.27 & 70.91 & 86.87 & \underline{21.51} & 74.82 & 75.97 & 84.21 & \textbf{76.47} \\
        w/o Credit & 69.44 & 63.64 & \underline{91.92} & 18.28 & 74.10 & \textbf{81.40} & \underline{85.96} & 52.94 \\
        w/o Dim Rwd. & 69.78 & 61.82 & \textbf{93.94} & \textbf{22.58} & \textbf{76.98} & 75.97 & 82.46 & 64.71 \\
        w/o Ext. Dims & \underline{70.12} & \underline{72.73} & \textbf{93.94} & 15.05 & 73.38 & 79.84 & \underline{85.96} & \underline{70.59} \\
        Full Method & \textbf{70.97} & \textbf{76.36} & 89.90 & 16.13 & \underline{75.54} & \underline{80.62} & \textbf{87.72} & \textbf{76.47} \\
        \bottomrule
    \end{tabular*}
    \caption{Ablation study on PersonaMem evaluating the contribution of each component. The best result per column is bolded and the second-best is underlined. w/o Task Rwd., w/o Credit, w/o Dim Rwd., and w/o Ext. Dims denote variants without downstream task reward, fine-grained credit assignment, dimension setting reward, and extended dimensions respectively.}
    \label{tab:personamem-ablation}
\end{table*}

\begin{table*}[!t]
    \centering
    \footnotesize
    \renewcommand{\arraystretch}{1.10}
    \setlength{\tabcolsep}{4.5pt}
    \begin{tabular*}{\textwidth}{@{\hspace{6pt}}l@{\extracolsep{\fill}}lccccccc@{\hspace{6pt}}}
        \toprule
        Method & Backbone & Tokens In (k) & Tokens Out (k) & Total (k) & Calls & B1 & F1 & LLM-Judge \\
        \midrule
        A-MEM & GPT-4o-mini & 912.63 & 236.81 & 1{,}149.44 & 1{,}175.47 & 8.81 & 9.22 & 18.85 \\
        Mem0 & GPT-4o-mini & 1{,}483.44 & 209.95 & 1{,}693.39 & 1{,}602.20 & 18.19 & 23.34 & 40.62 \\
        LightMem & GPT-4o-mini & 79.24 & 20.53 & 99.77 & 41.65 & 19.38 & 24.77 & 44.79 \\
        Ours & Qwen3-4B & 31.17 & 15.89 & 47.06 & 4.60 & 22.85 & 28.64 & 52.08 \\
        \bottomrule
    \end{tabular*}
    \caption{Comparison of memory construction cost and open-domain QA performance between the proposed method and three memory management baselines. Tokens In and Tokens Out denote mean input and output token counts per dialogue in thousands. Total is the sum of Tokens In and Tokens Out. Calls is the average number of LLM requests per dialogue. The cost metrics cover memory construction only. B1 denotes BLEU-1. F1 is token-level F1 score. LLM-Judge denotes the LLM-as-Judge score.}
    \label{tab:locomo-cost-quality}
\end{table*}

To verify the necessity of each key module for dialogue memory, we conduct supplementary ablation experiments on the PersonaMem test set with the 35B variant, using the same variants as in Table~\ref{tab:budget-ablation}. As shown in Table~\ref{tab:personamem-ablation}, Full Method achieves the best Overall score of 70.97. Removing the downstream task reward reduces Overall to 69.27, a drop of 1.70 percentage points that is the largest among all variants, confirming that downstream-verifiable reward remains the core alignment signal for dialogue memory. Removing fine-grained credit assignment and dimension setting reward decreases Overall to 69.44 and 69.78 respectively, indicating that dimension-level attribution and structural constraints contribute complementarily to comprehensive performance. Removing extended dimensions yields Overall of 70.12 with the smallest drop, yet New-Ideas declines from 16.13 to 15.05, consistent with the observation in Table~\ref{tab:budget-ablation} that extended dimensions primarily supplement input-specific information and provide limited marginal gain when the candidate dimension pool already covers major preferences and facts. Some ablation variants outperform Full Method on individual subtasks. For example, w/o Dim Rwd. reaches 93.94 on Recall-Reason while Full Method achieves only 89.90. However, these local gains are accompanied by marked drops on other subtasks, and Overall remains below Full Method in all cases, demonstrating that each module targets cross-subtask aggregate utility rather than extreme performance on any single subtask. These trends align with the ablation conclusions in Table~\ref{tab:budget-ablation}, validating the design rationale of the proposed method across different task types.

\subsection{Dialogue Memory Input Construction Ablation}
\label{app:d3}

\begin{figure}[t!]
    \centering
    \includegraphics[width=0.85\linewidth]{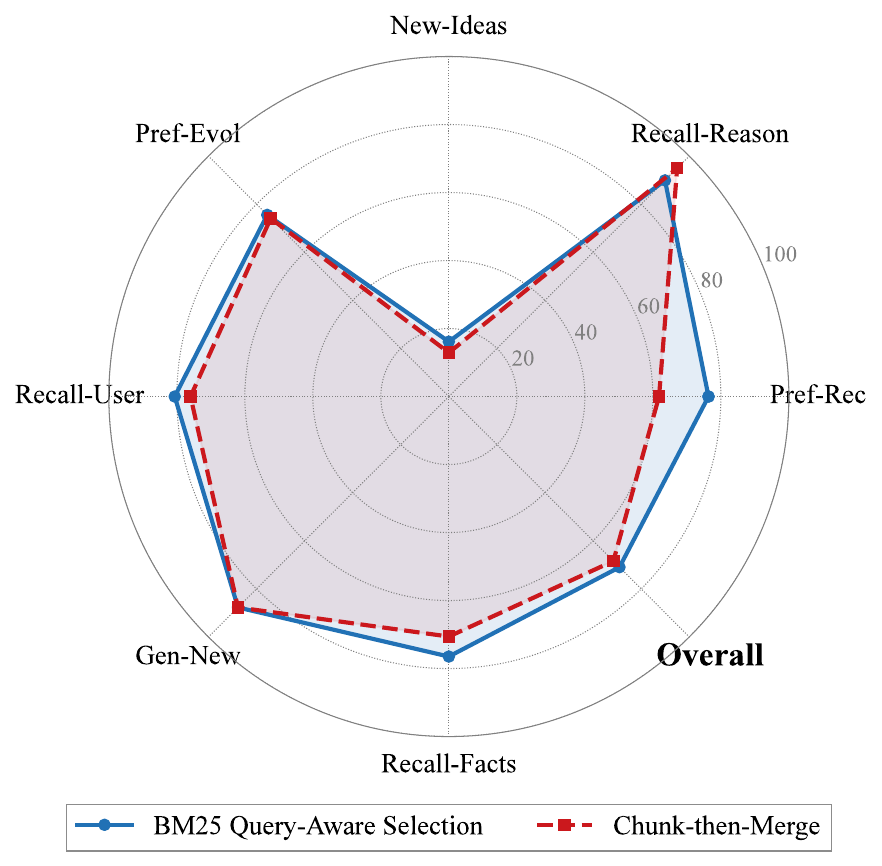}
    \caption{Comparison of BM25 query-aware selection and chunk-then-merge strategies on PersonaMem subtasks.}
    \label{fig:input-ablation-radar}
\end{figure}

We use query-aware BM25 history selection on PersonaMem to match the training procedure. On LoCoMo, we use chunk-then-merge, and on HaluMem, we accumulate chunk memories. In the PersonaMem ablation, we vary only the history input construction, holding the 35B generator, answer model, and PersonaMem-v1 test set fixed. Figure~\ref{fig:input-ablation-radar} shows that BM25 outperforms chunk-then-merge by 2.55 percentage points in Overall score, with particularly large gains on subtasks requiring precise fact retrieval, including Pref-Rec, Recall-User, and Recall-Facts. Chunk-then-merge leads only on Recall-Reason, likely because longer contiguous dialogue segments help trace reasoning chains. With chunk-then-merge, our method still outperforms all PersonaMem baselines in Overall score. We report LoCoMo results in Table~\ref{tab:locomo-generalization} and HaluMem results in Table~\ref{tab:halumem-generalization}.

\section{Inference Cost Comparison}
\label{app:e}

Table~\ref{tab:locomo-cost-quality} reports memory construction costs and open-domain QA scores on LoCoMo. The baseline costs are from Table~3 of the LightMem paper~\cite{lightmem2026}, and the baseline QA scores are from the open-domain results in Table~1 of the DeltaMem paper~\cite{zhang2026deltamem}. We measured our memory construction costs in a separate rerun. Our method averaged 47.06k tokens and 4.60 LLM requests per dialogue. This token count is about 47\% of the count \mbox{reported} for LightMem. Our method achieved 22.85 BLEU-1, 28.64 F1, and an LLM-Judge score of 52.08. This is not a controlled comparison. Construction workflows, tokenizers, and QA evaluations differ.

To evaluate the inference cost of the proposed method relative to profile-generation baselines, we conduct a unified comparison among BUMP, LettinGo, and our method on the Amazon Clothing domain. All three methods use Qwen3-4B as the memory generation backbone with their respective trained checkpoints, and are evaluated under identical hardware conditions with single-sample inference, decoding temperature of 0, maximum generation length of 1{,}024 tokens, and a test set of 1{,}200 samples. As shown in Table~\ref{tab:inference-cost}, our method achieved higher NDCG@10 and Recall@10 than both baselines. It also generated more output tokens and took longer per sample.

\begin{table}[!htb]
    \centering
    \setlength{\tabcolsep}{0pt}
    \begin{tabular*}{\linewidth}{@{\hspace{6pt}}l@{\extracolsep{\fill}}cccc@{\hspace{6pt}}}
        \toprule
        Method & Tokens & Latency & NDCG@10 & Recall@10 \\
        \midrule
        BUMP & 181.45 & 2.58 & 0.140 & 0.264 \\
        LettinGo & 187.60 & 2.63 & 0.146 & 0.273 \\
        Ours & 267.63 & 3.93 & \textbf{0.168} & \textbf{0.296} \\
        \bottomrule
    \end{tabular*}
    \caption{Inference cost comparison of three methods on the Amazon Clothing domain. Tokens denotes average output tokens per sample. Latency is measured in seconds.}
    \label{tab:inference-cost}
\end{table}

\section{Ethics Statement}
\label{app:f}

The publicly available datasets used in this work, including Amazon Reviews, PersonaMem, HaluMem, and LoCoMo, are used for academic research purposes in accordance with their respective licenses, and the conversational benchmarks consist of synthetic or de-identified data that contain no personally identifiable information. The Budget dataset is derived from merchant business records on a large-scale e-commerce advertising platform, where all merchant identifiers are anonymized, only aggregate statistics are reported, and the data are used within the scope authorized by the service agreements between the platform and merchants. The online copywriting experiment was conducted within the standard operating procedures of the platform. The generated content is grounded in authentic merchant business data, passes the platform's content compliance review, and contains no false or exaggerated claims. Merchants retain full autonomy over advertising decisions, the experiment does not alter any billing or entitlement logic, and all effectiveness metrics are analyzed only at the aggregate level. Furthermore, since generative memory inherently constructs structured profiles of merchants or users, practical deployment must adhere to the data minimization principle and applicable data protection regulations, and the generated memory content must be used only within authorized scopes.

\section{Prompts}
\label{app:g}

\subsection{Memory Generation Prompt}

\begin{figure*}[t]
\centering
\includegraphics[width=\linewidth]{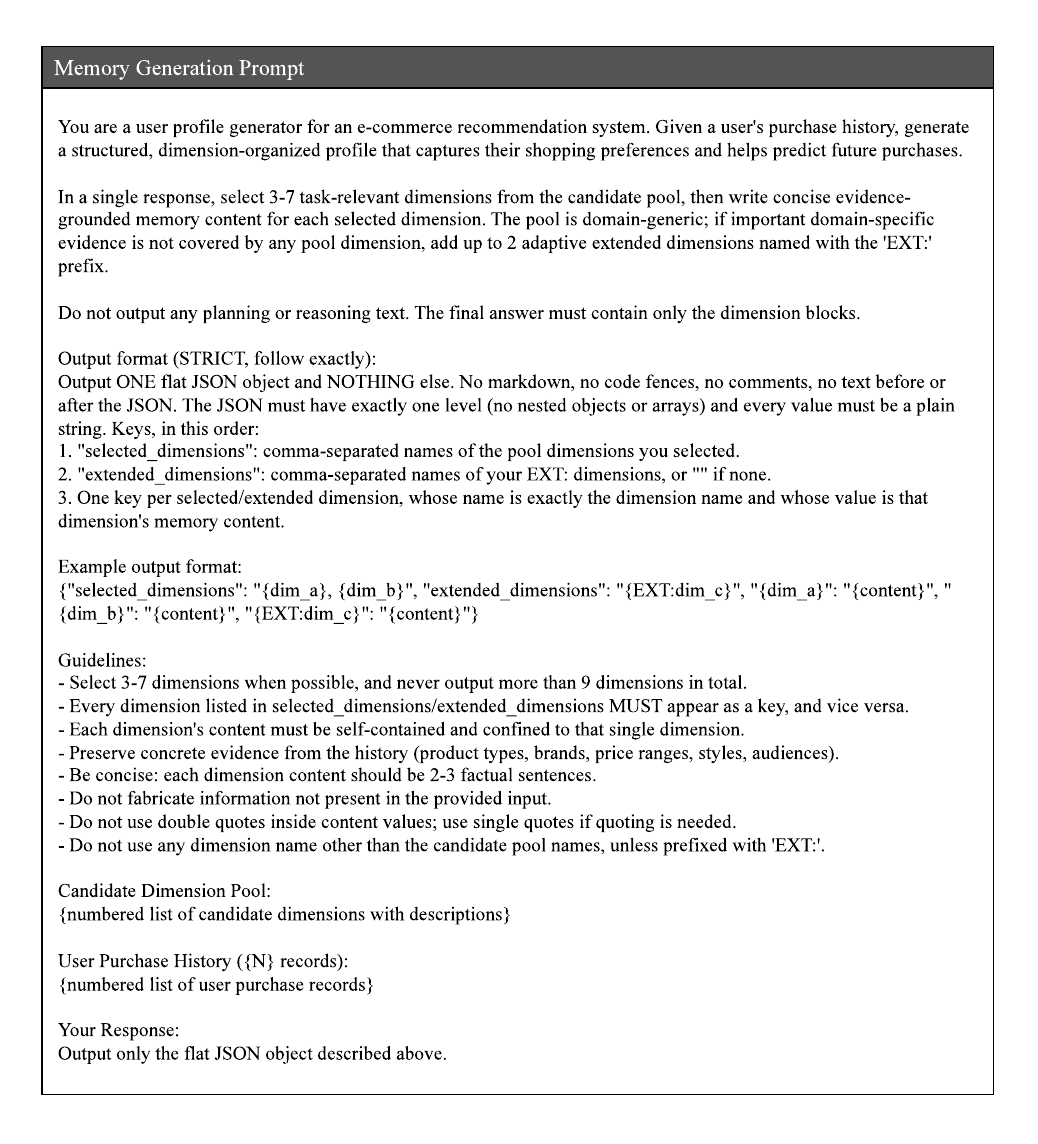}
\caption{Memory generation prompt on the Amazon dataset.}
\label{fig:mem-prompt}
\end{figure*}

\subsection{Budget Prediction Dependency-Declaration Prompt}

\begin{figure*}[t]
\centering
\includegraphics[width=\linewidth]{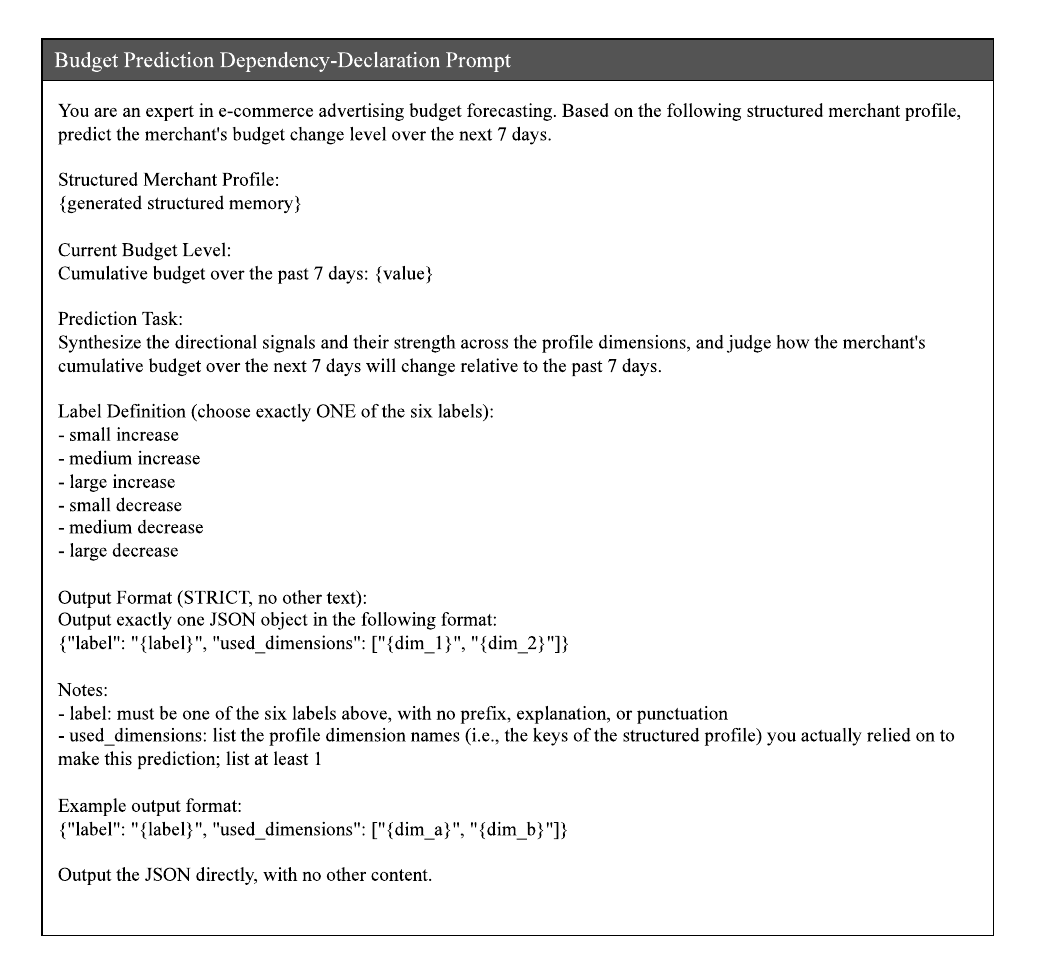}
\caption{Dependency-declaration prompt for budget prediction.}
\label{fig:dep-prompt}
\end{figure*}

\subsection{Dimension Setting Reward Prompt}

\begin{figure*}[t]
\centering
\includegraphics[width=\linewidth]{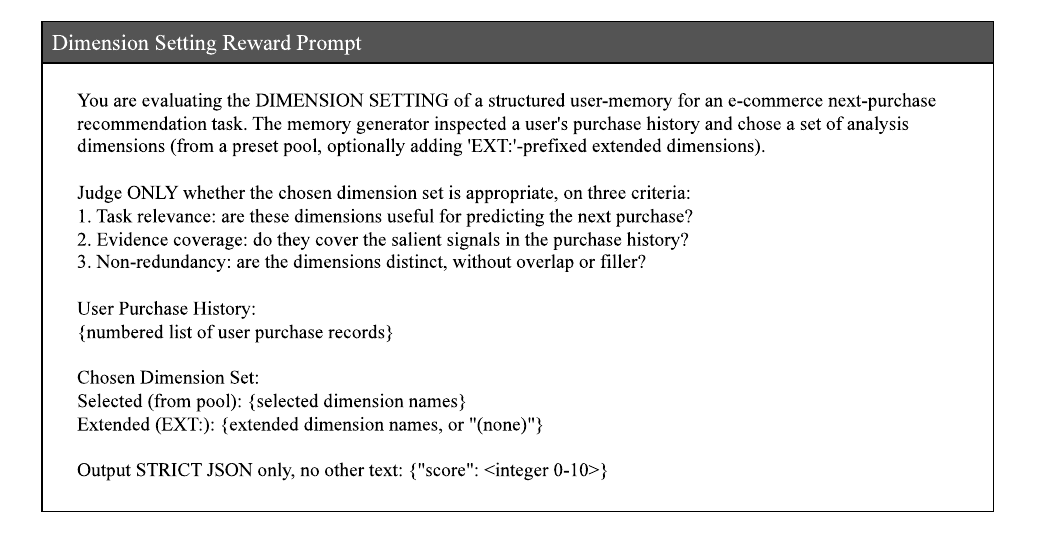}
\caption{Dimension setting judge prompt.}
\label{fig:dim-prompt}
\end{figure*}


\end{document}